\documentclass{article}

\PassOptionsToPackage{table}{xcolor}

 \usepackage[main, final]{neurips_2026}

\usepackage{adjustbox}
\usepackage{graphicx}
\usepackage{caption}
\usepackage{subcaption}
\usepackage{printlen}
\usepackage{float}
\usepackage{placeins}
\usepackage{wrapfig}
\usepackage{multirow}
\usepackage{booktabs}
\usepackage{pifont}
\usepackage{makecell}
\usepackage{nicefrac}
\usepackage{url}
\usepackage{yhmath}
\usepackage{stmaryrd}
\usepackage{verbatim}
\usepackage{amsmath}
\usepackage{algorithm}
\usepackage{algpseudocode}
\usepackage{amsfonts}
\usepackage{microtype}
\usepackage{pgf}
\usepackage{pgfplots}
\usepackage{tabularx}
\usepackage{mathtools}
\usepackage{ifthen}
\usepackage{soul}
\usepackage{tikz}
\usetikzlibrary{angles,quotes,3d,math,arrows.meta,calc,positioning,fit,backgrounds,decorations.pathreplacing,calligraphy,shapes,shapes.multipart}
\usepackage{xcolor}

\newcommand{\TODO}[1]{\textbf{\color{red}[TODO: #1]}}

\newcommand{\nick}[1]{\textbf{{\color{ourturquoise}[Nick: #1]}}}
\newcommand{\miguel}[1]{\textbf{{\color{ourblue}[Miguel: #1]}}}
\newcommand{\stefan}[1]{\textbf{{\color{ouryellow}[Stefan: #1]}}}
\newcommand{\llm}[1]{{\color{orange}[\textbf{Note for Agents:} #1]}}

\newcommand{\omitforsubmission}[1]{{\color{ourpurple}#1}}
\newcommand{\remove}[1]{{\color{ourorange}#1}}
\newcommand{\draft}[1]{{\color{gray}#1}}
\newcommand{\compactversion}[1]{#1}

\renewcommand{\TODO}[1]{}

\renewcommand{\nick}[1]{}
\renewcommand{\miguel}[1]{}
\renewcommand{\llm}[1]{}
\renewcommand{\stefan}[1]{}
\renewcommand{\compactversion}[1]{}
\renewcommand{\omitforsubmission}[1]{}
\renewcommand{\draft}[1]{}
\renewcommand{\remove}[1]{}

\definecolor{ourgreen}{RGB}{46, 204, 113}
\definecolor{ourgreenborder}{RGB}{39, 174, 96}
\definecolor{ourblue}{RGB}{52, 152, 219}
\definecolor{ourblueborder}{RGB}{41, 128, 185}
\definecolor{ourorange}{RGB}{230, 126, 34}
\definecolor{ourorangeborder}{RGB}{211, 84, 0}
\definecolor{ourred}{RGB}{231, 76, 60}
\definecolor{ourredborder}{RGB}{192, 57, 43}
\definecolor{ouryellow}{RGB}{241, 196, 15}
\definecolor{ouryellowborder}{RGB}{243, 156, 18}
\definecolor{ourpurple}{RGB}{155, 89, 182}
\definecolor{ourpurpleborder}{RGB}{142, 68, 173}
\definecolor{ourturquoise}{RGB}{26, 188, 156}
\definecolor{ourturquoiseborder}{RGB}{22, 160, 133}
\definecolor{ourturquoise}{RGB}{26, 188, 156}
\definecolor{ourturquoiseborder}{RGB}{22, 160, 133}
\definecolor{ourwhite}{RGB}{236, 240, 241}
\definecolor{ourwhiteborder}{RGB}{189, 195, 199}
\definecolor{ourgray}{RGB}{149, 165, 166}
\definecolor{ourgrayborder}{RGB}{127, 140, 141}

\usepackage[utf8]{inputenc} %
\usepackage[T1]{fontenc}    %
\usepackage{hyperref}       %
\usepackage{url}            %
\usepackage{booktabs}       %
\usepackage{amsfonts}       %
\usepackage{nicefrac}       %
\usepackage{microtype}      %
\usepackage{xcolor}         %
\usepackage[capitalise,noabbrev]{cleveref}

\usepackage{fvextra}

\DefineVerbatimEnvironment{verbatim}{Verbatim}{
  breaklines=true,
  breakanywhere=true
}

\title{Latent Motion Alignment for Video Diffusion}

\author{%
  Nick Stracke\thanks{Equal contribution.} \quad
  Kolja Bauer\footnotemark[1] \quad
  Björn Ommer \\[4mm]
  CompVis @ LMU Munich\\
  Munich Center for Machine Learning (MCML) \\
}

\begin{document}

\maketitle

\begin{abstract}
Video diffusion models often fail in precisely the dimension that distinguishes videos from images: motion. Standard reconstruction and flow-matching objectives in pixel or VAE-latent space are dominated by appearance, so visually similar clips can be treated as close even when their underlying dynamics differ. We propose Latent Motion Alignment, a training-time objective that compares predicted and ground-truth videos in a learned motion space. This space is learned by training a compact encoder to describe how one latent frame changes into the next, while a decoder ensures that the resulting token captures information needed to model the transition. Once learned, the encoder is frozen and used as an auxiliary loss for fine-tuning video diffusion models. The motion module is used only during training and adds no inference-time cost. We validate that the learned space separates motion rather than appearance shortcuts, improves motion-sensitive generation metrics, and enables fine-grained Olympic diving generation where jump type and score depend on subtle temporal structure.
\end{abstract}

\section{Introduction}

Video diffusion models have become remarkably effective at synthesizing visually plausible clips \cite{hacohen2026ltx,wan2025wan,yang2024cogvideox}, but they still often fail at the property that sets video apart from image generation: motion. A generated video may preserve the subject, background, lighting, and overall appearance while producing weak action, incorrect pose evolution, or physically implausible temporal dynamics \cite{huang2024vbench}. These failures are especially consequential when the semantics of a video are determined less by static appearance than by how the scene evolves over time.

Olympic diving provides a concrete stress test for this issue, because subtle differences in fast, detailed motion can determine the semantic label and quality of a performance.
Two clips may share the same pool, camera angle, platform, lighting, and athlete appearance, yet differ in the jump type, rotation direction, body configuration, entry, and score. In such cases, the decisive information is not what the scene looks like in individual frames, but how the body moves through time. A model that treats these clips as nearly identical because their appearance is similar has missed the signal that matters. More broadly, many fine-grained video domains exhibit the same structure: appearance is partly controlled or repetitive, while the relevant semantic variation lies in subtle temporal dynamics.

\begin{figure}[t]
    \centering
    \includegraphics[width=\linewidth]{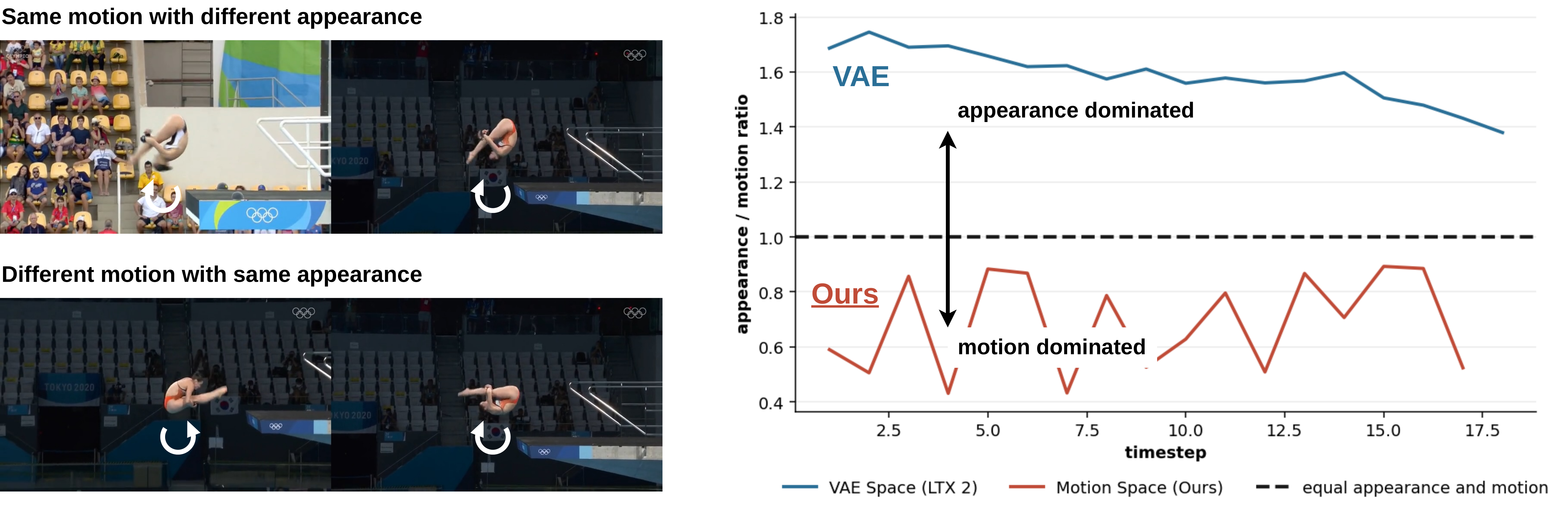}
    \caption{\textbf{Motivating example.} Appearance-dominated embeddings place visually similar dives close together, even when the underlying motions differ. In contrast, our learned motion space separates clips according to motion. We compare dives with 2.5 somersaults in pike position, where the white arrow indicates the rotation direction. We measure embedding deltas in both our learned motion space and the video model latent space when varying either motion or appearance independently (see~\cref{subsec:motion_space} for details). The resulting delta ratios (right) reveal whether motion or appearance dominates each representation.}
    \label{fig:motivation_diving_distance}
\end{figure}

This failure reflects how errors are aggregated in standard video diffusion training. Reconstruction and flow-matching losses in RGB or VAE-latent space measure discrepancies in high-dimensional representations dominated by texture, color, background, and identity \cite{rombach2022high,chefer2025videojam}. In Olympic diving, for example, small differences in body configuration or angular velocity can decide how a dive is judged, yet contribute little to such an appearance-dominated loss. \Cref{fig:motivation_diving_distance} illustrates this issue: appearance-dominated spaces can place visually similar dives close together, although a motion-aware representation should separate them.

We propose \emph{Latent Motion Alignment}, a training-time loss for video diffusion models that makes this motion signal explicit. The idea is to compare predicted and ground-truth videos in a learned motion space rather than only in pixel or VAE space. This motion space is learned from latent transitions: an encoder extracts a compact token describing how one latent frame changes into the next, while a decoder is trained to use this token to model the target frame from the source frame. The resulting token is therefore encouraged to encode transition information rather than static appearance.

We then use this learned motion space as an auxiliary supervision signal for video diffusion training. Given a pretrained video diffusion backbone, we adapt the motion encoder to the model's one-step clean-latent predictions, freeze it, and penalize the backbone when its prediction induces a different motion token than the corresponding ground-truth video. At inference time, the generator is unchanged and incurs no additional architectural or computational cost.

The central technical question is whether this learned space is a useful motion target rather than another appearance-dominated feature space. We therefore evaluate the representation itself, test shortcut-resistant variants, compare against external motion targets such as optical flow and point tracks \cite{teed2020raft,zholus2025tapnext,karaev2025cotracker3,jeong2025track4gen}, and measure downstream video-generation quality. In our experiments, Latent Motion Alignment improves motion-sensitive metrics while preserving appearance quality, and enables a diving application in which generation can be conditioned on jump type and score.

In summary, we make the following contributions:
\begin{itemize}
    \item We introduce Latent Motion Alignment, a training-time loss that supervises video diffusion models by aligning predicted and ground-truth motion in a learned latent space.
    \item We learn a latent motion space from frame transitions and adapt it to the one-step clean-latent prediction domain of video diffusion backbones, enabling motion-sensitive supervision without optical flow, point tracks, or other hand-designed motion targets.
    \item We show improved motion generation quality and demonstrate fine-grained generation of Olympic diving videos where semantic correctness depends on accurate temporal structure.
\end{itemize}

\section{Related Work}

\paragraph{Motion supervision for video diffusion training}

A growing body of work improves video diffusion by augmenting the denoising objective with signals that explicitly target temporal dynamics. We distinguish two forms. The first is \emph{implicit, through joint denoising}: VideoJAM~\cite{chefer2025videojam} jointly denoises appearance and an associated motion field (e.g.\ optical flow), so motion supervision emerges from the joint reconstruction loss without a separate auxiliary term. The second is \emph{explicit, through an auxiliary loss against a hand-designed motion target}. Track-based approaches~\cite{jeong2025track4gen,fei2025sam2videox} align intermediate diffusion features with point correspondences from external trackers, forcing the model to preserve spatial identity over time. Optical-flow-loss methods~\cite{wu2025flowloss} compare generated and ground-truth flow fields and typically reweight supervision across noise levels, since flow estimates degrade at high noise. Geometry-aware variants impose cross-frame depth or structural consistency~\cite{wu2025geometry}.
In both styles, an external estimator; tracker, flow network, or depth predictor; defines the supervision target, which is typically attached to raw pixel-space outputs or intermediate backbone features. Our method also uses an explicit auxiliary loss, but differs in two respects. First, the motion target is \emph{learned} rather than hand-designed, removing dependence on external-estimator failure modes such as occlusion, fast or articulated motion, and topology change. Second, we supervise the model's one-step clean-latent prediction rather than pixel outputs or intermediate features, so the auxiliary objective lives in the domain the backbone natively predicts.

\paragraph{Learning motion representations}

A separate line of work factors motion from appearance into a learned representation~\cite{stracke2026motionembeddings}. Typically, an encoder maps an adjacent frame pair (or short clip) to a compact latent, and a decoder or world model uses this latent with a source frame to predict the target. The latent is not supervised by physical actions; it captures the motion-like information needed to transform source into target. Latent action models~\cite{schmidt2024learning,bruce2024genie,ye2025latent,liang2025clam} learn discrete or continuous action-like latents from unlabeled video, which can later be grounded to robot actions with less labeled data, used for control, or used as a world-model action space. The closest inspiration for our method is DisMo~\cite{resslerantal2025dismo}, which targets open-world motion transfer; we adopt its encoder-plus-conditional-decoder skeleton in Stage I-A.

Our work changes the \emph{purpose} of this learned representation. Prior methods use motion or action latents at inference time for generation, prediction, transfer, or control: the latent is conditioned on, decoded from, transferred across examples, or grounded to actions. To our knowledge, none use such a learned motion space as a training-time target for a video diffusion backbone. We repurpose it as a motion alignment loss while leaving the backbone's inference path unchanged.

\paragraph{Motion conditioning and controllable video generation}

A third direction uses motion as generator input rather than supervision. One branch conditions on user-supplied motion: Motion Prompting~\cite{geng2024motionprompting}, DragNUWA~\cite{yin2023dragnuwa}, and MotionStream~\cite{shin2025motionstream} take trajectories, drag points, or flow fields as input and let the backbone synthesize appearance. Another branch first generates motion, then conditions on it: MoAlign~\cite{bhowmik2025moalign} and motion-decomposed models such as MoVideo~\cite{liang2024movideo} produce an intermediate motion representation that is rendered into video frames.

In contrast, our method does not use the motion token as conditioning: the motion module is used only during training, and the deployed model keeps the same inputs and generation path as the unmodified backbone. Motion conditioning is therefore complementary to our objective; in principle the two could be combined.

\section{Method}

\subsection{Overview}

Our goal is to improve motion generation in video diffusion models by adding an auxiliary objective that emphasizes errors in temporal dynamics. We use $F_\theta$ for the video diffusion backbone, $E_\psi$ for the motion encoder, and $D_\omega$ for the conditional transition decoder. The motion space is defined directly in the latent space of the video model, so training does not require decoding latents back to pixels. We follow the flow-matching paradigm~\cite{lipman2023flow,liu2022rectified,albergo2023building} throughout, and use a superscript $\tau \in [0,1]$ for diffusion/flow time and a subscript $t$ for video time.

\paragraph{Video backbone and one-step clean prediction} A clean latent video is
\[
\mathbf{x}_{1:T} = \{\mathbf{x}_1, \dots, \mathbf{x}_T\} \sim p_{\mathrm{data}},
\qquad
\mathbf{x}_t \in \mathbb{R}^{C \times H \times W},
\]
where each $\mathbf{x}_t$ is a clean VAE latent.
For a flow time $\tau \in [0,1]$, a noisy latent video on the linear interpolant is
\begin{equation}
\label{eq:interp}
\mathbf{z}_{1:T}^{\tau}
= (1-\tau)\,\boldsymbol{\epsilon}_{1:T} + \tau\,\mathbf{x}_{1:T},
\qquad
\boldsymbol{\epsilon}_{1:T} \sim \mathcal{N}(\mathbf{0},\mathbf{I}),
\end{equation}
so $\tau{=}0$ is the noise endpoint and $\tau{=}1$ is the clean endpoint. The corresponding velocity target is $\mathbf{v}_{1:T} = \mathbf{x}_{1:T} - \boldsymbol{\epsilon}_{1:T}$. The video backbone is trained to predict this velocity,
\begin{equation}
\label{eq:lvideo}
\mathbf{v}_{\theta,1:T} = F_{\theta}\!\left(\mathbf{z}_{1:T}^{\tau},\,\tau\right),
\qquad
\mathcal{L}_{\mathrm{video}}
= \mathbb{E}_{\tau,\,\mathbf{x}_{1:T},\,\boldsymbol{\epsilon}_{1:T}}\!
\left\|\mathbf{v}_{\theta,1:T} - \mathbf{v}_{1:T}\right\|_2^2,
\end{equation}
which we refer to as the standard video flow-matching loss~\cite{lipman2023flow}. From the velocity prediction we obtain the corresponding one-step clean-latent prediction by projecting to the clean endpoint,
\begin{equation}
\label{eq:onestep}
\mathbf{x}_{\theta,1:T}^{\tau}
= \mathbf{z}_{1:T}^{\tau} + (1-\tau)\,\mathbf{v}_{\theta,1:T}.
\end{equation}

\begin{figure}
    \centering
    \includegraphics[width=0.8\linewidth]{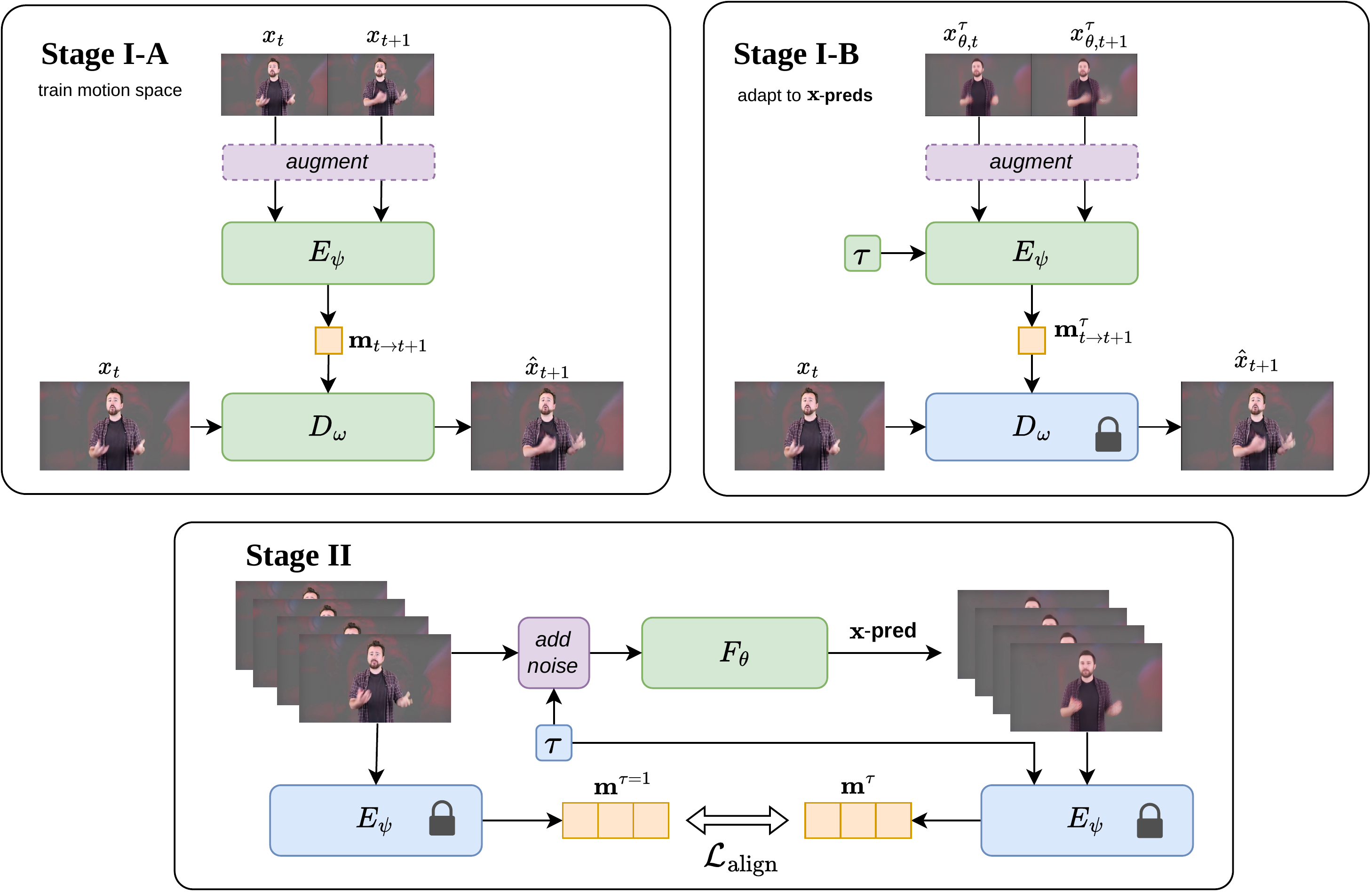}
    \caption{\textbf{Method overview.} Stage I-A learns a clean latent motion space from adjacent VAE latents pairs. Stage I-B freezes $D_\omega$ and adapts the $\tau$-conditioned encoder $E_\psi$ to one-step clean-latent predictions of a frozen backbone. Stage II freezes $E_\psi$ and adds a motion alignment loss while fine-tuning the video diffusion backbone.}
    \label{fig:method}
\end{figure}

\paragraph{Three-stage construction.} The method has three stages, summarized in~\Cref{fig:method}. Stage I-A learns a motion space on clean adjacent latent pairs. The encoder $E_\psi$ maps a transition $(\mathbf{x}_t,\mathbf{x}_{t+1})$ to a compact motion token, and the decoder $D_\omega$ is trained to model the target latent from the source latent and the motion token. The decoder is used only as a training scaffold: its role is to shape a token space that is useful for latent transitions.

Stage I-B adapts the encoder to the input distribution it will see during the video diffusion training. Since Stage II applies $E_{\psi}$ to one-step predictions $\mathbf{x}_{\theta}^{\tau}$, the encoder must be robust to prediction errors at intermediate backbone times. We therefore freeze $D_{\omega}$ and only fine-tune the encoder, which we further condition on the timestep of the one-step predictions.

Stage II freezes $E_\psi$ and uses it as a motion-sensitive loss to the standard video objective during training of the backbone.

\paragraph{Why the prediction domain.} Operating on the one-step prediction $\mathbf{x}_\theta^\tau$ rather than on pixels avoids backpropagating through the VAE decoder, which substantially reduces memory and time, and aligns the auxiliary supervision with the backbone's native prediction target so the gradient signal is cleaner than supervision applied in pixel space. Because the predictions $\mathbf{x}_\theta^\tau$ at intermediate $\tau$ are imperfect, Stage I-B is needed to make $E_\psi$ robust to that input domain.

\subsection{Stage I-A: Learning a clean latent motion representation}

We first learn the motion space using only clean VAE latents, before exposing $E_\psi$ to imperfect one-step predictions. For each adjacent pair $(\mathbf{x}_t,\mathbf{x}_{t+1})$, the encoder produces a motion token
\[
\mathbf{m}_{t \rightarrow t+1}
= E_{\psi}(\mathbf{x}_t,\mathbf{x}_{t+1}),
\]
and $D_\omega$ is trained to model the transition from $\mathbf{x}_t$ to $\mathbf{x}_{t+1}$ via conditional flow matching in latent space. We sample a flow time $\tau$, form the noisy target frame $\mathbf{z}_{t+1}^{\tau}$ following Eq. \eqref{eq:interp} with target velocity $\mathbf{v}_{t+1} = \mathbf{x}_{t+1} - \boldsymbol{\epsilon}_{t+1}$, and minimize
\begin{equation}
\label{eq:lclean}
\mathcal{L}_{\mathrm{clean}}
= \mathbb{E}_{t,\,\tau,\,\boldsymbol{\epsilon}_{t+1}}
\left\|
D_{\omega}\!\left(
\mathbf{z}_{t+1}^{\tau},\,\tau,\,\mathbf{x}_{t},\,\mathbf{m}_{t \rightarrow t+1}
\right)
- \mathbf{v}_{t+1}
\right\|_2^2.
\end{equation}
The decoder thus learns to denoise $\mathbf{x}_{t+1}$ from $\mathbf{z}_{t+1}^{\tau}$ given the source latent $\mathbf{x}_t$ and the motion token, which pressures the token to encode the transition $\mathbf{x}_t \to \mathbf{x}_{t+1}$.

\subsection{Stage I-B: Adapting the encoder to one-step predictions}

\paragraph{Two flow times.} Stage I-B is the only place in the method where two distinct flow times appear simultaneously, so we disambiguate them with subscripts. Let $\tau_{\mathrm{bb}}$ denote the backbone flow time used to corrupt the input video for the frozen video model, and $\tau_{\mathrm{dec}}$ denote the decoder flow time used by $D_\omega$. They are sampled independently.

\paragraph{Frozen-backbone one-step predictions.} Given a clean latent video $\mathbf{x}_{1:T}$, we sample $\tau_{\mathrm{bb}}$, form $\mathbf{z}_{1:T}^{\tau_{\mathrm{bb}}}$ via Eq.~\eqref{eq:interp}, run the frozen pretrained backbone $F_\theta$ as in Eq.~\eqref{eq:lvideo} to obtain $\mathbf{v}_{\theta,1:T}$, and use Eq.~\eqref{eq:onestep} to project to a one-step clean-latent prediction $\mathbf{x}_{\theta,1:T}^{\tau_{\mathrm{bb}}}$.

\paragraph{$\tau$-conditioned encoder adaptation.} We freeze $D_\omega$ and re-parameterize $E_\psi$ to accept the backbone flow time as an additional argument through adaptive normalization. The adapted token is
\[
\mathbf{m}^{\tau_{\mathrm{bb}}}_{t \rightarrow t+1}
= E_{\psi}\!\left(
\mathbf{x}_{\theta,t}^{\tau_{\mathrm{bb}}},\,
\mathbf{x}_{\theta,t+1}^{\tau_{\mathrm{bb}}};\,
\tau_{\mathrm{bb}}
\right).
\]
The decoder is supervised exactly as in Eq.~\eqref{eq:lclean}, with its own flow time $\tau_{\mathrm{dec}}$, the clean target $\mathbf{x}_{t+1}$, and the adapted token $\mathbf{m}^{\tau_{\mathrm{bb}}}_{t \rightarrow t+1}$ in place of $\mathbf{m}_{t \rightarrow t+1}$:
\begin{equation}
\label{eq:ladapt}
\mathcal{L}_{\mathrm{adapt}}
= \mathbb{E}_{t,\,\tau_{\mathrm{dec}},\,\boldsymbol{\epsilon}_{t+1},\,\tau_{\mathrm{bb}}}
\left\|
D_{\omega}\!\left(
\mathbf{z}_{t+1}^{\tau_{\mathrm{dec}}},\,\tau_{\mathrm{dec}},\,\mathbf{x}_{t},\,
\mathbf{m}^{\tau_{\mathrm{bb}}}_{t \rightarrow t+1}
\right)
- \mathbf{v}_{t+1}
\right\|_2^2.
\end{equation}
Only $E_\psi$ receives gradients here. The result is a single $\tau$-conditioned encoder that produces tokens useful for clean transition modeling, whether its inputs are noisy one-step predictions or clean latents. We then freeze $E_\psi$ for Stage II.

\subsection{Stage II: Backbone training with motion alignment}

\paragraph{Motion token along the prediction trajectory.} Let $F_\theta$ be the trainable video backbone (initialized from the same checkpoint used in Stage I-B). Given a sampled training noise level $\tau$, the backbone produces a velocity $\mathbf{v}_{\theta,1:T}$ as in Eq.~\eqref{eq:lvideo} and we obtain the one-step clean-latent prediction $\mathbf{x}_{\theta,1:T}^{\tau}$ via Eq.~\eqref{eq:onestep}. We define a single motion token by passing the corresponding adjacent prediction pair and noise level through the frozen encoder,
\begin{equation}
\label{eq:mtoken}
\mathbf{m}^{\tau}_{t \rightarrow t+1}
\;:=\;
E_{\psi}\!\left(\mathbf{x}_{\theta,t}^{\tau},\,\mathbf{x}_{\theta,t+1}^{\tau};\,\tau\right).
\end{equation}
At the clean endpoint $\tau{=}1$ the interpolant collapses to $\mathbf{z}^{\tau=1}=\mathbf{x}$, so by construction $\mathbf{x}_{\theta}^{\tau=1}=\mathbf{x}$ regardless of $F_\theta$, and $\mathbf{m}^{\tau=1}_{t \rightarrow t+1} = E_\psi(\mathbf{x}_t,\mathbf{x}_{t+1};\,\tau{=}1)$ depends only on the clean latents. We therefore evaluate the $\tau{=}1$ token directly on the clean pair, without running the backbone.

\paragraph{Alignment loss and final objective.} We anchor the motion token along the prediction trajectory to its value at the clean endpoint:
\begin{equation}
\label{eq:lalign}
\mathcal{L}_{\mathrm{align}}
= \mathbb{E}_{\tau,\,\mathbf{x}_{1:T},\,\boldsymbol{\epsilon}_{1:T}}
\left[
\sum_{t=1}^{T-1}
\left\|
\mathbf{m}^{\tau}_{t \rightarrow t+1}
-
\mathbf{m}^{\tau=1}_{t \rightarrow t+1}
\right\|_2^2
\right].
\end{equation}
Because $E_\psi$ is frozen, the alignment loss does not modify the motion space itself; it only pushes the backbone's intermediate-$\tau$ predictions to induce the same motion as the clean transition $\mathbf{x}_t\to\mathbf{x}_{t+1}$. We combine it with the standard video objective $\mathcal{L}_{\mathrm{video}}$ from Eq.~\eqref{eq:lvideo},
\begin{equation}
\label{eq:ltotal}
\mathcal{L}
= \mathcal{L}_{\mathrm{video}} + \lambda_{\mathrm{align}}\,\mathcal{L}_{\mathrm{align}},
\end{equation}
where $\lambda_{\mathrm{align}}$ controls the strength of the auxiliary supervision. In our experiments we apply this objective during fine-tuning of pretrained backbones, but the formulation only requires access to the model's one-step clean-latent predictions and is otherwise architecture-agnostic.

\paragraph{Inference.} The motion module is used only during training. At inference time, generation relies solely on $F_\theta$ and incurs no additional computation from $E_\psi$ or $D_\omega$.

\subsection{Preventing Shortcuts}
\label{sec:preventing_shortcuts}
Since $E_\psi$ has access to $x_{t+1}$, which $D_\omega$ tries to reconstruct, a shortcut solution exists where the encoder embeds the actual target frame in the motion token instead of encoding motion. To prevent that, we use latent augmentations~\cite{resslerantal2025dismo}, add additional context frames, and only reconstruct a center crop of the target frame to compensate for camera motion.

\section{Experiments}

\subsection{Implementation Details}

The LTX-2 results in~\Cref{tab:main_vbench} use LTX-2 19B~\cite{hacohen2026ltx} as the backbone and were trained with the official LTX-2 codebase, using the same SFT dataset in all runs.
We train for 15k optimization steps with a global batch size of 32 on 32 H200 GPUs and use a learning rate of $10^{-4}$. We adapt the backbone with LoRA modules~\cite{hu2022lora} of rank 256 inserted into the self-attention, cross-attention, and feed-forward linear layers. For Track4Gen, we sweep blocks to find the feature map best suited for track supervision in~\Cref{fig:appendix_ltx_track_block}. We find that block $43$ is the most suitable. The supervision signal is obtained from TapNext~\cite{zholus2025tapnext} tracks that we down-project to the video model's latent space resolution. 

The motion encoder $E_\psi$ is implemented as a ViT-L~\cite{dosovitskiy2020image} operating on pairs of adjacent video VAE latent frame pairs. We use 3D axial RoPE~\cite{su2024roformer} such that the motion encoder can distinguish spatial and temporal positions across the two input frames. The conditional flow-matching decoder $D_\omega$ is implemented as an SiT-L~\cite{ma2024sit}. For efficiency, we concatenate the clean context latent and noisy target latent along the channel dimension. The decoder thus denoises a single latent tensor conditioned on the motion token, for which 2D RoPE is sufficient.
For both the Stage I-B encoder adaptation and the Stage II motion alignment loss, we sample the backbone noise level $\tau_{\mathrm{bb}}$ from the native training schedule of LTX-2, so that the one-step clean-latent predictions used as encoder inputs follow the same noise-level distribution the backbone was originally trained on.

To demonstrate that our method is backbone-agnostic, we also apply it to CogVideoX-5b-I2V. We fine-tune LoRA modules of rank 128 on its attention layers for 8.5k steps with $\lambda_{\text{align}}=4$, using the same batch size and learning rate, at $720\times480$ with 49 frames at a nominal 12 fps. A single model covers both settings: we drop the image conditioning with probability 0.5 during training, and at sampling use all-zero image conditioning for T2V and the same start frames as for LTX-2 for TI2V.

\subsection{Data and evaluation protocol}
\label{subsec:data_eval}

We use two complementary data regimes. The first is an open-domain video set used for the motion-space and open-domain video generation experiments. It is built from Pexels~\cite{UmiMarch_OpenVideo_2025} and Koala36M~\cite{wang2025koala} videos, both of which provide pre-annotated captions. To focus training on complex, fast, and high-magnitude motion, we estimate optical flow for each clip with RAFT~\cite{teed2020raft} and retain only the top 10\% of samples by motion magnitude. 
For Koala, we additionally filter by the annotated aesthetic score with a threshold of $4.5$. Finally, we retime all videos to approximately 30 fps by estimating the original frame rate with Visual Chronometer~\cite{gao2026pulse} and then resampling accordingly. This retiming only standardizes backbone training and evaluation; the motion encoder does not assume a fixed frame rate. We trim clips to 89 frames (3 seconds). For training the video models, we resize the videos to 768x448 pixels. 

The second data regime is a diving-specific dataset used as a motion-sensitive stress test and downstream application. It combines two sources: First, we collect official Olympic broadcast footage and run our own annotation pipeline to identify dive attempts, clip boundaries, and extract dive metadata and scores. This pipeline uses Google Gemini 3 Flash Preview~\cite{google2025gemini3flash} with structured decoding (prompt in~\Cref{gemini-prompt}). This includes high-quality slow-motion clips, which we retime accordingly. The annotation quality is validated on a subset by human annotators. Second, we include examples from MTL-AQA~\cite{parmar2019and}. For these examples, we use the provided MTL-AQA annotations, but rescrape the corresponding videos to obtain the highest available visual quality. The final dataset contains 8.5k high-quality clips with metadata, 7k from our annotation pipeline, and 1.5k from MTL-AQA. Diving videos are an interesting testbed because many clips share a similar static appearance, while the jump type, rotation, entry, and score depend on subtle temporal structure.

For downstream generation, we evaluate text-to-video (T2V), and text-image-to-video (TI2V) settings. We report VBench~\cite{huang2024vbench} motion and appearance metrics using the VideoJAM-bench \cite{chefer2025videojam} prompt suite. Following~\cite{zheng2025vbench} we additionally report the \textit{Extended Motion Score} computed as the weighted average of the motion smoothness and dynamics degree with weight $1$, and subject consistency and background consistency with weights $0.5$. For the TI2V setting, we select the first frame of T2V generated videos for a corresponding prompt as the fixed start frame for all models per prompt.

\subsection{Open-Domain Video Generation}
\label{subsec:video_gen_exp}

\begin{table}[t]
\centering
\caption{Comparison of appearance and motion quality on VideoJAM-bench~\cite{chefer2025videojam} using VBench metrics \cite{huang2024vbench}. To ensure a fair comparison, we fine-tune all methods, including the baseline, with the same training pipeline and dataset within each backbone. We show results for two backbones: LTX-2~\cite{hacohen2026ltx}, using its official single-stage pipeline, and CogVideoX-5b-I2V, using all-zero image conditioning for T2V. We average scores across 5 seeds; \Cref{tab:vbench_16seed} in the appendix reports 95\% confidence intervals over 16 seeds for the LTX-2 comparison.}
\setlength{\tabcolsep}{4.5pt}
\begin{tabular}{lclccc}
\toprule
Backbone & Setting & Method & Motion Score & Ext. Motion Score & Appearance \\
\midrule
\multirow{6}{*}{LTX-2~\cite{hacohen2026ltx}}
 & \multirow{3}{*}{T2V} & Baseline & 88.94 & 90.56 & 75.08 \\
 &  & Track4Gen~\cite{jeong2025track4gen} & 91.53 & 91.77 & 74.90 \\
 &  & \textbf{Ours} & \textbf{92.81} & \textbf{92.72} & \textbf{76.63} \\
\cmidrule(l){2-6}
 & \multirow{3}{*}{TI2V} & Baseline & 81.35 & 87.06 & \textbf{76.05} \\
 &  & Track4Gen & 82.35 & 87.67 & 76.01 \\
 &  & \textbf{Ours} & \textbf{85.52} & \textbf{88.98} & 75.90 \\
\midrule
\multirow{4}{*}{CogVideoX~\cite{yang2024cogvideox}}
 & \multirow{2}{*}{T2V} & Baseline & 69.32 & 77.73 & 74.42 \\
 &  & \textbf{Ours} & \textbf{76.76} & \textbf{83.01} & \textbf{77.54} \\
\cmidrule(l){2-6}
 & \multirow{2}{*}{TI2V} & Baseline & 84.94 & 87.83 & 75.78 \\
 &  & \textbf{Ours} & \textbf{87.06} & \textbf{89.08} & \textbf{76.03} \\
\bottomrule
\end{tabular}
\label{tab:main_vbench}
\end{table}

\begin{table}[t]
\centering
\caption{Comparison of appearance and motion quality on the VideoJAM-bench prompt suite~\cite{chefer2025videojam} using VBench metrics~\cite{huang2024vbench} in the T2V setting. Table adapted from~\cite{chefer2025videojam}. Motion and Appearance are unweighted means of the per-metric scores, and therefore differ from the aggregates reported in~\cite{chefer2025videojam}.}
\begin{tabular}{lccc}
\toprule
Method & Motion Score & Ext. Motion Score & Appearance \\
\midrule
CogVideo5B~\cite{yang2024cogvideox} & \underline{92.4} & \underline{92.2} & 72.7 \\
RunWay Gen3~\cite{runway_gen3_2024} & 91.4 & 91.5 & 74.0 \\
Mochi~\cite{genmo2024mochi} & 88.2 & 89.4 & 70.8 \\
Sora~\cite{brooks2024videogenerationmodelsworld} & 90.4 & 91.2 & 76.0 \\
Kling 1.5~\cite{kling15_2024} & 82.0 & 88.1 & \textbf{77.3} \\
VideoJAM-30B~\cite{chefer2025videojam} & 90.7 & 91.6 & 74.1 \\
LTX-2~\cite{hacohen2026ltx} & 82.6 & 87.2 & 76.0 \\
\textbf{Ours} & \textbf{92.8} & \textbf{92.7} & \underline{76.6} \\
\bottomrule
\end{tabular}
\label{tab:vbench_comparison}
\end{table}

\begin{figure}[t]
    \centering
    \includegraphics[width=0.95\linewidth]{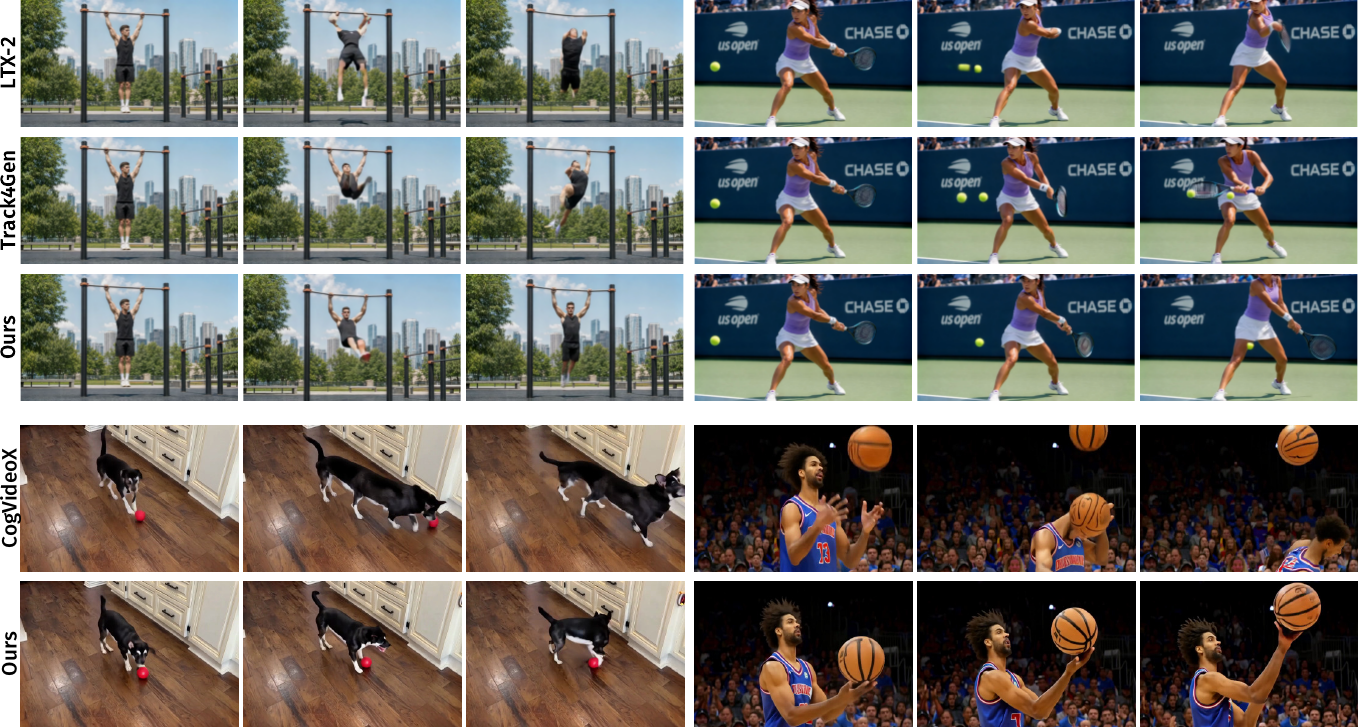}
    \caption{Qualitative comparison of video generation performance on the LTX-2~\cite{hacohen2026ltx} (top) and CogVideoX (bottom) backbones. On both backbones, our model generates more coherent motion and preserves object structure more consistently than the baseline, avoiding artifacts such as disappearing or distorted body parts. For a fair comparison, all models use the same starting frame and random seed. \Cref{fig:appendix_ltx_qual_samples} shows more examples.}
    \label{fig:koala_samples}
\end{figure}

We evaluate the downstream effect of our motion-alignment loss on video generation quality.
We first compare in a maximally controlled setting, where LTX-2, Track4Gen, and our model all use the same LTX-2 backbone, official training pipeline, and SFT dataset described in~\Cref{subsec:data_eval}. This isolates the effect of the motion-alignment objective from differences in architecture, data, or implementation. As shown in~\Cref{tab:main_vbench}, our model substantially improves the motion metrics over both baselines in both T2V and TI2V generation, while maintaining or even improving appearance metrics.
\Cref{fig:koala_samples} provides a qualitative comparison of our model's performance to the two baselines. Compared with LTX-2 and Track4Gen, our model produces more coherent motion and preserves object structure more consistently, avoiding failures such as disappearing or distorted body parts.
The improvements carry over to a second backbone: on CogVideoX, our method improves the Motion Score by $+7.44$ in T2V and $+2.12$ in TI2V while maintaining appearance. \Cref{subsec:encoder_transfer} shows that a motion encoder can also be transferred across backbones with lightweight adaptation.
We also compare against recent off-the-shelf video models in~\Cref{tab:vbench_comparison}. Since these models differ in architecture, training data, and post-training, this comparison contextualizes absolute performance rather than isolating the training objective. These scores are not directly comparable to the fine-tuned models in~\Cref{tab:main_vbench}. Using reported VideoJAM-bench results~\cite{chefer2025videojam} plus our evaluations of LTX-2 and our final model, we find that our model achieves the best motion scores while maintaining competitive appearance fidelity. In the appendix, we further report confidence intervals across 16 generation seeds (\Cref{tab:vbench_16seed}) and extend the analysis with additional motion metrics based on point tracking (\Cref{tab:point_tracking}).

\subsection{Motion Space Analysis}
\label{subsec:motion_space}

\begin{table}[t]
    \centering
    \caption{Stage-I motion-space ablations. Warp quality measures whether the token-conditioned flow-matching decoder can reconstruct the next latent frame. Shortcut-resistance metrics probe whether the motion token relies on easy appearance cues.}
    \begin{tabular}{lccccc}
        \toprule
        \multirow{2}{*}[-3pt]{Config} & \multicolumn{3}{c}{Warp Quality} & \multicolumn{2}{c}{Shortcut Resistance (PSNR)} \\
        \cmidrule(lr){2-4} \cmidrule(lr){5-6}
         & rFID $\downarrow$ & SSIM $\uparrow$ & PSNR $\uparrow$ & wrong target motion $\downarrow$ &  wrong context $\downarrow$ \\
        \midrule
        \textbf{Ours} & \textbf{1.96} & \textbf{0.87} & \underline{25.91} & \textbf{8.38} & \textbf{8.48} \\
        w/o Stage I-B & 2.06 & 0.86 & 26.03 & 8.57 & 8.49 \\
        w/o augmentations & 2.40 & 0.85 & 25.59 & 8.55 & 8.71 \\
        w/o extra context  & 2.20 & 0.83 & 25.19 & 8.68 & 8.63 \\
        w/o cropping & 2.34 & 0.85 & 25.57 & 8.68 & 8.63 \\
        \bottomrule
    \end{tabular}
    \label{tab:warper_ablation}
\end{table}

\begin{figure}[t]
    \centering
    \includegraphics[width=0.7\linewidth]{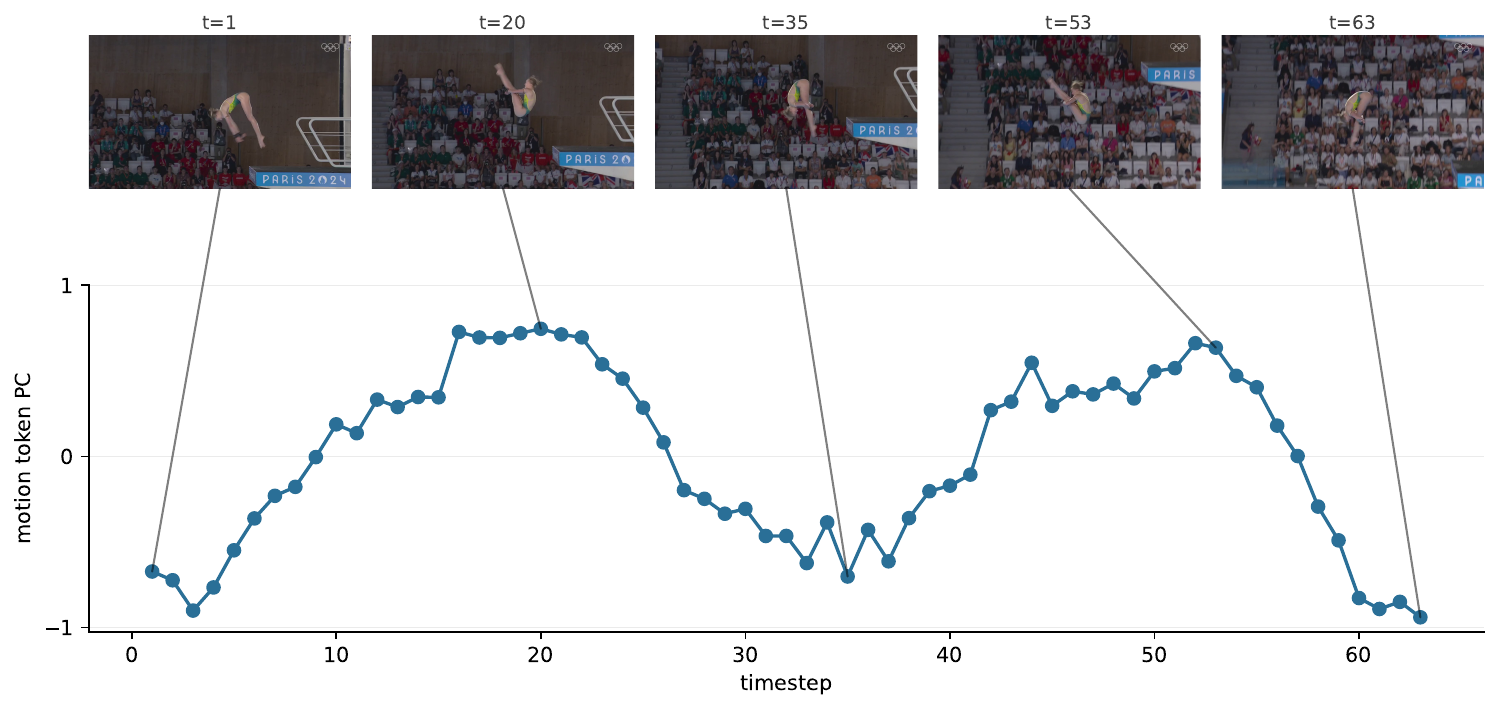}
    \caption{Principal component projection of learned motion tokens over time for a diver performing two somersaults. The cyclic trajectory follows the phase of the rotation.}
    \label{fig:sommersault_pca}
\end{figure}

We analyze the representation learned by the Stage-I motion encoder to investigate the supervision signal used by our motion-alignment loss. The desired property is not simply next-frame reconstruction: the token should retain transition information that determines motion while suppressing static appearance cues. This distinction matters because the Stage-II motion-alignment loss compares predicted and target videos in this token space. If the token primarily encoded appearance shortcuts, the auxiliary loss would reinforce appearance matching rather than motion alignment.

We first evaluate this quantitatively through the Stage-I ablations in~\Cref{tab:warper_ablation}. The reconstruction metrics measure whether the token carries enough information for the decoder to model the next latent frame from the current one. The shortcut-resistance probes are intended to test whether this performance comes from transition information rather than appearance leakage. We show that our prevention mechanisms work, as our method has the highest reconstruction metrics without exploiting shortcuts, as shown by the metrics. See \Cref{sec:shortcut_metrics} for an explanation of the shortcut metrics.   

Next, we utilize diving as a testbed for analyzing the properties of our embedding space. Using our annotations, we can independently control for motion (jump type) and appearance (diver, background, etc.).
In~\Cref{fig:motivation_diving_distance}, we analyze how these factors affect distances in the video model’s VAE latent space and in our learned motion embedding space. For a reference clip, we retrieve (i) a clip with the same dive type but different appearance, and (ii) a clip with the same appearance but a different dive type. We then embed all clips in both spaces and measure the embedding deltas induced by changing either appearance or motion independently. Finally, we compute the ratio between motion-induced and appearance-induced deltas for each representation.
The VAE latent space is largely dominated by appearance, assigning larger distances to changes in diver identity or scene context than to changes in motion. In contrast, our learned motion embeddings are substantially more sensitive to motion differences while remaining comparatively invariant to appearance changes. This suggests that the learned representation disentangles motion from visual appearance and organizes clips primarily according to dynamics.
To further investigate the structure of the learned space, we visualize the PCA of motion embeddings across time for a single dive in~\Cref{fig:sommersault_pca}. The main principal component follows the cyclic progression of the diver’s rotation, reflecting the temporal phases of the motion. This behavior indicates that the embedding space captures meaningful motion dynamics and phase information, rather than merely encoding static visual content.

\paragraph{Loss-weight ablation.} We ablate the weight of the motion-alignment loss in~\Cref{tab:loss_weight_ablation_i2v}; $\lambda_{\text{align}}=8$ performs best and is used in all LTX-2 experiments.

\begin{table}[t]
\centering
\caption{Loss-weight ablation for our motion-alignment objective in the TI2V setting described in~\cref{subsec:video_gen_exp}. For this sweep we train all models for 10k steps and use the same evaluation protocol as the main open-domain generation results.}
\begin{tabular}{cccc}
\toprule
Loss Weight & Motion Score & Ext. Motion Score & Appearance \\
\midrule
1  & 81.9 & 87.5 & 76.3 \\
2  & 81.7 & 87.4 & 76.2 \\
4  & 84.4 & 88.5 & 76.0 \\
8  & \textbf{85.5} & \textbf{88.9} & 75.9 \\
16 & 81.1 & 87.5 & \textbf{76.5} \\
\bottomrule
\end{tabular}
\label{tab:loss_weight_ablation_i2v}
\end{table}

\subsection{Diving Video Generation}
\label{subsec:diving_gen}

\begin{figure}[t]
    \centering
    \includegraphics[width=0.8\linewidth]{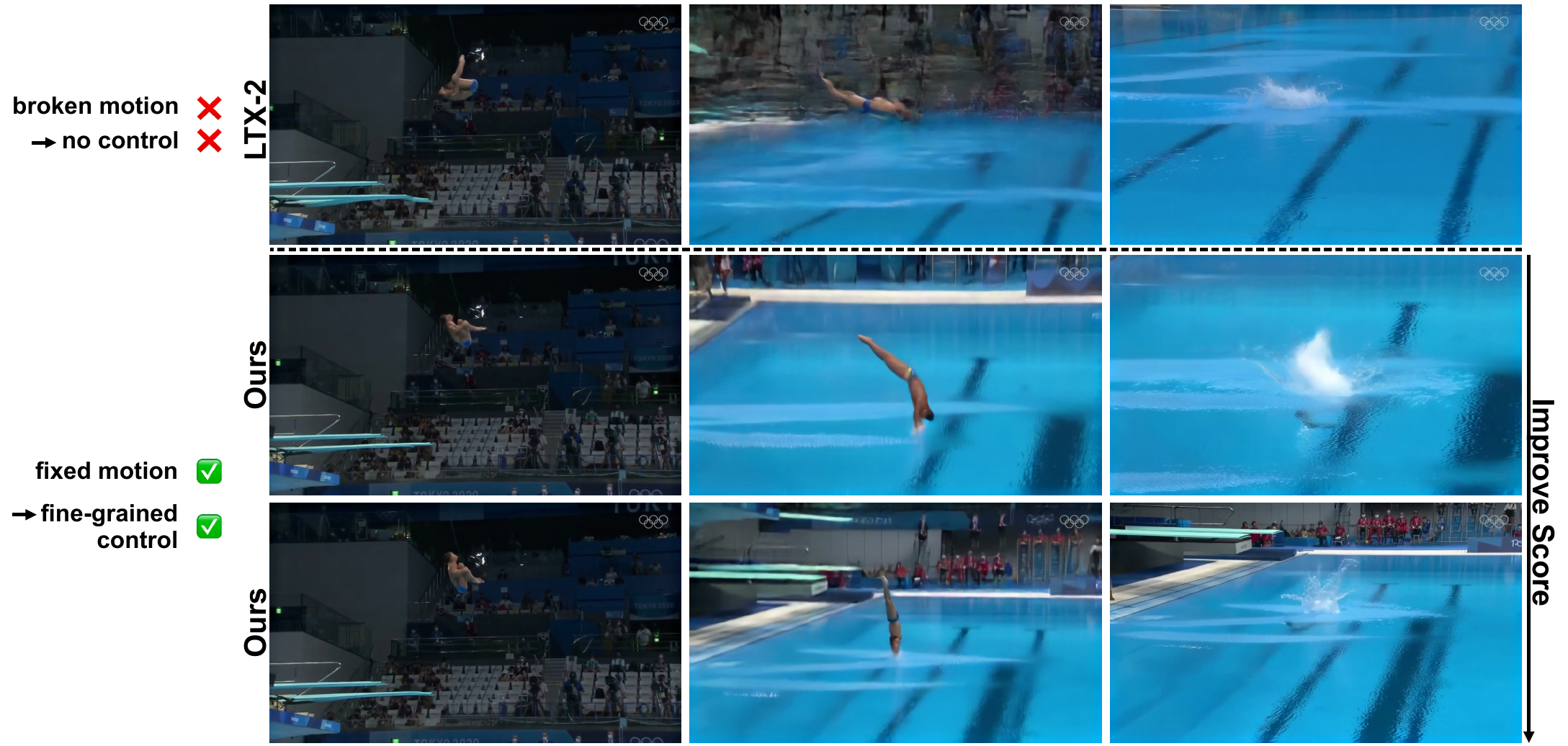}
    \caption{Score-conditioned generation of the same dive. Our improved motion generation enables the model to follow fine-grained conditioning signals, such as the target Olympic dive score, while generating coherent and realistic motion from the same start frame and dive type. In contrast, the LTX-2~\cite{hacohen2026ltx} model produces incoherent motion and fails to reliably respond to the conditioning inputs.}
    \label{fig:diving_score_magnification}
\end{figure}

We study diving video generation as an application where challenging, complex motions define the semantics of a video. We fine-tune both LTX-2 and our model on the annotated diving data introduced in~\Cref{subsec:data_eval}. For our model, we first fine-tune the motion encoder on unlabeled latent transitions from these videos and then freeze it, whereas all open-domain results use a single frozen encoder evaluated on held-out prompts. The dive attributes below condition only the video model. We condition the models on the number of somersaults, number of twists, rotation direction, body position, and completeness score through learned embeddings that we concatenate to the text tokens and process jointly by a shallow transformer, before feeding them into the cross-attention of the video model.
The goal is to generate videos that respect the specified jump type and to explore whether score conditioning changes the details of the same nominal jump. We observe that our motion alignment improves the model's ability to generate the complex motions involved in diving. As a consequence, this enables our model to incorporate fine-grained conditioning signal like dive type and score, as shown in~\Cref{fig:diving_score_magnification}: While the LTX-2 model struggles to generate coherent motion, our model generates smooth motion consistent to the conditioning signal. When conditioning on a higher score, the diver enters the water more vertically, splashing less water.
To quantify this effect, we conduct a blinded two-alternative forced-choice user study. Given a start frame and a randomly sampled dive condition, participants see two videos generated by LTX-2 and our model from identical inputs. For each pair, they select the video that better follows the dive conditioning (semantic consistency) and the video whose motion appears more physically natural (motion naturalness). Across 20 video pairs and 11 participants (220 judgments per criterion), our model is preferred in 67.3\% of comparisons for semantic consistency and in 62.7\% for motion naturalness.

\section{Conclusion}

We presented a motion alignment loss for video diffusion models that supervises motion in a learned latent space. Rather than supervising only in RGB or VAE-latent space, where flow-matching losses can be dominated by appearance, we learn a motion encoder that encodes latent frame transitions in a compact latent space. We adapt this motion encoder to one-step predictions of the video model to enable utilizing it efficiently during training.
During training of the video diffusion model, we compare predicted and ground-truth videos in a learned motion space.
The motion encoder is frozen during video-model fine-tuning and removed at inference time, leaving the deployed backbone architecture and inference cost unchanged.
Across open-domain and diving experiments, our learned supervision significantly improves motion generation while preserving appearance quality, especially in complex, high-motion settings. We demonstrate on the diving domain that the improved motion quality unlocks fine-grained control over complex motions.

\paragraph{Limitations.}
Learning our motion space in a VAE latent space is computationally efficient, but may upper-bound motion fidelity, especially when the underlying VAE has high temporal compression (e.g.\ 8$\times$ for LTX-2). Recovering finer-grained motion may require operating at a higher temporal resolution or in pixel space.

Because the motion encoder is conditioned on the backbone's noise level $\tau$ via adaptive normalization, the adapted encoder is coupled to that backbone family and would need to be re-adapted for a different backbone.

\section{Acknowledgments}

This project has been supported by the Horizon Europe project ELLIOT (GA No.\ 101214398), the project ``GeniusRobot'' (01IS24083) funded by the Federal Ministry of Research, Technology and Space (BMFTR), the BMWE ZIM-project (No.\ KK5785001LO4) ``conIDitional LoRA'', and the German Federal Ministry for Economic Affairs and Energy within the project ``NXT GEN AI METHODS - Generative Methoden für Perzeption, Prädiktion und Planung''. The authors gratefully acknowledge the Gauss Center for Supercomputing for providing compute through the NIC on JUWELS/JUPITER at JSC and the HPC resources supplied by the NHR@FAU Erlangen.

Further, we would like to thank Owen Vincent for continuous technical support.

{
\small
\bibliographystyle{plain}
\bibliography{main}
}

\clearpage
\appendix

\crefalias{section}{appendix}
\crefalias{subsection}{appendix}

\section{Additional Quantitative Results}
\label{app:quantitative}

This section expands the open-domain video generation results from~\cref{subsec:video_gen_exp}. \Cref{tab:main_vbench_extended} gives the per-metric breakdown corresponding to the controlled comparison in~\cref{tab:main_vbench}, \cref{tab:vbench_16seed} reports confidence intervals for the LTX-2 comparison across 16 generation seeds, \cref{tab:point_tracking} reports additional motion metrics based on point tracking, and~\cref{tab:vbench_comparison_extended} gives the per-metric breakdown corresponding to the broader model comparison in~\cref{tab:vbench_comparison}.

\begin{table}[H]
\centering
\small
\setlength{\tabcolsep}{2.5pt}
\begin{tabular}{lccccccccc}
\toprule
& \multicolumn{4}{c}{Appearance Metrics} & \multicolumn{2}{c}{Motion Metrics} & & \multicolumn{2}{c}{Aggregated Metrics} \\
\cmidrule(lr){2-5} \cmidrule(lr){6-7} \cmidrule(lr){9-10}
Method & Aesthetic & Image & Subject & Background & Motion & Dynamic & & Motion & Appearance \\
& Quality & Quality & Consistency & Consistency & Smooth. & Degree & &  &  \\
\midrule

\multicolumn{10}{l}{\textit{T2V}} \\

LTX-2~\cite{hacohen2026ltx}
& 51.57 & 62.16 & 92.36 & 94.24 & \textbf{98.34} & 79.53 &
& 88.94 & 75.08 \\

Track4Gen~\cite{jeong2025track4gen}
& 51.64 & 61.47 & 92.24 & 94.26 & 98.22 & 84.84 &
& 91.53 & 74.90 \\

\textbf{Ours}
& \textbf{53.21} & \textbf{65.03} & \textbf{93.48} & \textbf{94.78} & 98.29 & \textbf{87.34} &
& \textbf{92.81} & \textbf{76.63} \\

\midrule

\multicolumn{10}{l}{\textit{TI2V}} \\

LTX-2~\cite{hacohen2026ltx}
& 54.04 & 60.64 & \textbf{94.05} & 95.47 & \textbf{98.95} & 63.75 &
& 81.35 & \textbf{76.05} \\

Track4Gen~\cite{jeong2025track4gen}
& \textbf{54.22} & 60.49 & 93.82 & \textbf{95.52} & 98.92 & 65.78 &
& 82.35 & 76.01 \\

\textbf{Ours}
& 53.96 & \textbf{60.65} & 93.73 & 95.27 & 98.85 & \textbf{72.19} &
& \textbf{85.52} & 75.90 \\

\bottomrule
\end{tabular}
\caption{Extended version of the LTX-2 results in~\cref{tab:main_vbench}. The table breaks the controlled VideoJAM-bench comparison into the individual VBench appearance and motion metrics used to compute the aggregated Motion and Appearance scores. LTX-2 numbers use the official single-stage pipeline~\cite{hacohen2026ltx}. To ensure a fair comparison, we fine-tune both the baseline and Track4Gen~\cite{jeong2025track4gen} as well as our setup on the same SFT dataset. Both Track4Gen and our setup use the same backbone as LTX-2~\cite{hacohen2026ltx}. For Track4Gen, we sweep blocks to find the feature map best suited for track supervision (\cref{fig:appendix_ltx_track_block}). We average scores across 5 seeds.}
\label{tab:main_vbench_extended}
\end{table}

\paragraph{Robustness across generation seeds.}
To quantify the uncertainty due to stochastic generation, we repeat the controlled LTX-2 comparison from~\cref{tab:main_vbench} with 16 generation seeds per prompt. For each seed, we average every VBench metric over all prompts and compute the aggregated scores. \Cref{tab:vbench_16seed} reports the mean across seeds together with the 95\% confidence interval, computed with a Student's $t$-distribution with 15 degrees of freedom. The per-method intervals overlap, because the seed affects all methods similarly. Since all methods share prompts, seeds and, for TI2V, start frames, we additionally report the paired per-seed difference between our method and each baseline, which removes this shared variation. The paired differences show that our motion improvements are significant in all comparisons except the Motion Score against Track4Gen in T2V, whose interval includes zero. In T2V, our method also improves appearance significantly. In TI2V, the appearance differences are at most $0.11$ points in both comparisons.

\begin{table}[H]
\centering
\small
\begin{tabular}{lccc}
\toprule
Method & Motion Score & Ext. Motion Score & Appearance \\
\midrule
\multicolumn{4}{l}{\textit{T2V}} \\
LTX-2      & 89.77 $\pm$ 3.06 & 90.94 $\pm$ 1.91 & 74.86 $\pm$ 0.62 \\
Track4Gen  & 92.06 $\pm$ 2.52 & 92.43 $\pm$ 1.59 & 74.64 $\pm$ 0.60 \\
\textbf{Ours} & \textbf{92.66 $\pm$ 1.87} & \textbf{93.13 $\pm$ 1.20} & \textbf{76.64 $\pm$ 0.36} \\
\cmidrule(l){1-4}
\textit{$\Delta$ vs.\ LTX-2}     & +2.88 $\pm$ 1.39 & +2.20 $\pm$ 0.86 & +1.77 $\pm$ 0.36 \\
\textit{$\Delta$ vs.\ Track4Gen} & +0.60 $\pm$ 0.90 & +0.70 $\pm$ 0.58 & +1.99 $\pm$ 0.32 \\
\midrule
\multicolumn{4}{l}{\textit{TI2V}} \\
LTX-2      & 83.07 $\pm$ 1.79 & 86.94 $\pm$ 1.14 & \textbf{76.00 $\pm$ 0.18} \\
Track4Gen  & 83.90 $\pm$ 1.73 & 87.46 $\pm$ 1.10 & 75.94 $\pm$ 0.21 \\
\textbf{Ours} & \textbf{86.99 $\pm$ 1.95} & \textbf{89.48 $\pm$ 1.25} & 75.89 $\pm$ 0.20 \\
\cmidrule(l){1-4}
\textit{$\Delta$ vs.\ LTX-2}     & +3.92 $\pm$ 1.01 & +2.54 $\pm$ 0.65 & $-$0.11 $\pm$ 0.09 \\
\textit{$\Delta$ vs.\ Track4Gen} & +3.09 $\pm$ 0.80 & +2.02 $\pm$ 0.53 & $-$0.05 $\pm$ 0.11 \\
\bottomrule
\end{tabular}
\caption{VBench scores of the controlled LTX-2 comparison in~\cref{tab:main_vbench} across 16 generation seeds on VideoJAM-bench, reported as mean $\pm$ 95\% confidence interval across seeds. $\Delta$ rows give the paired per-seed difference (Ours $-$ baseline), again as mean $\pm$ 95\% confidence interval.}
\label{tab:vbench_16seed}
\end{table}

\paragraph{Additional motion metrics.}
We complement VBench with point-tracking metrics computed with CoTracker3~\cite{karaev2025cotracker3} and TAPNext~\cite{zholus2025tapnext} for the LTX-2 comparison in~\cref{tab:main_vbench} (VideoJAM-bench, 128 prompts, five generation seeds). In each video, we track 512 query points sampled uniformly at random in the first frame, using identical queries across methods. We report the mean track length, i.e., the path length a point travels while visible, and the final-frame retention, i.e., the percentage of query points still visible in the last frame. Across both settings and trackers, our method produces substantially longer trajectories, while final-frame retention is lower. However, retention conflates several reasons why points may be lost: higher motion magnitudes cause more occlusions and more points to leave the frame; they are also intrinsically more challenging for trackers, even on real videos.

We instead want to assess whether our model's increased motion produces implausible trajectories that are harder to track than their magnitude alone would predict. We therefore report \emph{motion-conditioned disagreement}, comparing how rapidly CoTracker3 and TAPNext disagreement increases with motion magnitude for our model and the baseline. To compute it, at each timestep, for points considered reliable by both trackers throughout the trajectory so far (visible in both trackers and CoTracker3 confidence $\geq 0.95$), we measure (i) their positional disagreement and (ii) their average motion magnitude. The reported value is the fitted linear increase in disagreement per unit of motion magnitude, evaluated over the motion range shared by both models. Disagreement increases with motion for both models, but it increases more slowly for ours in both T2V and TI2V (slope difference $-0.38$, 95\% CI $[-0.64, -0.16]$ in T2V and $-0.24$, $[-0.42, -0.06]$ in TI2V; paired bootstrap over videos), indicating that the additional motion does not cause a proportional increase in ambiguous trajectories.

\begin{table}[H]
\centering
\small
\begin{tabular}{lccccc}
\toprule
& \multicolumn{2}{c}{Track Length (px)} & \multicolumn{2}{c}{Retention (\%)} & Motion-Cond. \\
\cmidrule(lr){2-3} \cmidrule(lr){4-5}
Method & CoTracker3 & TAPNext & CoTracker3 & TAPNext & Disagree. $\downarrow$ \\
\midrule
\multicolumn{6}{l}{\textit{T2V}} \\
LTX-2 & 57.01 & 83.66 & 61.73 & 64.89 & 1.28 \\
\textbf{Ours} & 70.28 & 101.06 & 52.41 & 55.80 & \textbf{0.90} \\
\midrule
\multicolumn{6}{l}{\textit{TI2V}} \\
LTX-2 & 54.08 & 74.76 & 69.90 & 73.94 & 1.04 \\
\textbf{Ours} & 65.48 & 92.24 & 61.84 & 64.97 & \textbf{0.80} \\
\bottomrule
\end{tabular}
\caption{Additional motion metrics based on point tracking on VideoJAM-bench for the LTX-2 comparison in~\cref{tab:main_vbench}. Track lengths are measured in pixels at the generated resolution of $768 \times 448$. Motion-conditioned disagreement is the increase in distance between the CoTracker3 and TAPNext positions (px) per unit of average point speed (px/frame).}
\label{tab:point_tracking}
\end{table}

\begin{table}[H]
\centering
\small
\setlength{\tabcolsep}{2.5pt}
\begin{tabular}{lcccccccc}
\toprule
& \multicolumn{4}{c}{Appearance Metrics} & \multicolumn{2}{c}{Motion Metrics} & \multicolumn{2}{c}{Aggregated Metrics} \\
\cmidrule(lr){2-5} \cmidrule(lr){6-7} \cmidrule(lr){8-9}
Method & Aesthetic & Image & Subject & Background & Motion & Dynamic & Motion & Appearance \\
& Quality & Quality & Consistency & Consistency & Smooth. & Degree &  &  \\
\midrule
CogVideo5B~\cite{yang2024cogvideox} 
& 51.1 & 52.9 & 91.3 & 95.3 & 97.3 & \textbf{87.5}
& \underline{92.4} & 72.7 \\

RunWay Gen3~\cite{runway_gen3_2024} 
& 55.1 & 55.1 & 90.7 & 95.2 & 98.4 & 84.4
& 91.4 & 74.0 \\

Mochi~\cite{genmo2024mochi} 
& 49.5 & 48.8 & 89.7 & 95.2 & 98.4 & 78.1
& 88.2 & 70.8 \\

Sora~\cite{brooks2024videogenerationmodelsworld} 
& 56.8 & 57.7 & 93.0 & 96.4 & 98.7 & 82.0
& 90.4 & 76.0 \\

Kling 1.5~\cite{kling15_2024} 
& \textbf{58.5} & 60.4 & \underline{93.9} & \textbf{96.5} & \textbf{99.2} & 64.8
& 82.0 & \textbf{77.3} \\

VideoJAM-30B~\cite{chefer2025videojam} 
& 51.2 & 55.9 & 93.0 & 96.1 & 99.0 & 82.3
& 90.7 & 74.1 \\

\textbf{Ours} 
& 53.2 & \textbf{65.0} & 93.5 & 94.8 & 98.3 & \underline{87.3}
& \textbf{92.8} & \underline{76.6} \\
\bottomrule
\end{tabular}
\caption{Extended version of~\cref{tab:vbench_comparison}. We report individual VBench appearance and motion metrics behind the aggregated T2V comparison on the VideoJAM-bench prompt suite~\cite{chefer2025videojam}. As in~\cref{tab:vbench_comparison}, the aggregated scores are unweighted means of the individual metrics.}
\label{tab:vbench_comparison_extended}
\end{table}

\section{Motion Encoder Transfer Across Backbones}
\label{subsec:encoder_transfer}

A trained motion encoder reflects the backbone and VAE latent space on which it was learned, but moving to a new backbone does not necessarily require training it from scratch. Prior work shows that pretrained diffusion models can be adapted to a new latent space with lightweight fine-tuning rather than retraining~\cite{he2025dcgen,chen2025dcvideogen}, and that a new VAE can be trained to be compatible with an existing latent space so that pretrained models need only minimal fine-tuning~\cite{zhao2024cvvae}. Following this observation, we fine-tune our LTX-2 motion encoder on CogVideoX latents for only 10k steps, compared with 330k steps when training the motion encoder from scratch, and use the result for Stage II on CogVideoX.

\Cref{tab:cogvideox_transfer} compares this transferred encoder to the standard setting from~\cref{tab:main_vbench}. The lightweight adaptation improves both motion scores over the CogVideoX baseline in T2V and TI2V while preserving appearance, reaching roughly 60\% of the motion gain obtained with an encoder trained from scratch. For example, the Motion Score improves by $+4.28$ versus $+7.44$ in T2V and by $+1.27$ versus $+2.12$ in TI2V. Training from scratch remains the better choice when the additional compute is available.

\begin{table}[H]
\centering
\begin{tabular}{lcccc}
\toprule
Method & Setting & Motion Score & Ext. Motion Score & Appearance \\
\midrule
CogVideoX & \multirow{3}{*}{T2V} & 69.32 & 77.73 & 74.42 \\
\textbf{Ours} (from scratch, 330k) &  & \textbf{76.76} & \textbf{83.01} & \textbf{77.54} \\
Ours (LTX-2 transfer, 10k) &  & 73.60 & 80.75 & 76.14 \\
\midrule
CogVideoX & \multirow{3}{*}{TI2V} & 84.94 & 87.83 & 75.78 \\
\textbf{Ours} (from scratch, 330k) &  & \textbf{87.06} & \textbf{89.08} & \textbf{76.03} \\
Ours (LTX-2 transfer, 10k) &  & 86.21 & 88.66 & 75.79 \\
\bottomrule
\end{tabular}
\caption{Motion encoder transfer on the CogVideoX backbone, using the same evaluation protocol as~\cref{tab:main_vbench}. The from-scratch rows correspond to the CogVideoX results in~\cref{tab:main_vbench}. We average scores across 5 seeds.}
\label{tab:cogvideox_transfer}
\end{table}

\section{Track-Supervision Baseline Details}

\begin{figure}[t]
    \centering
    \includegraphics[width=0.8\linewidth]{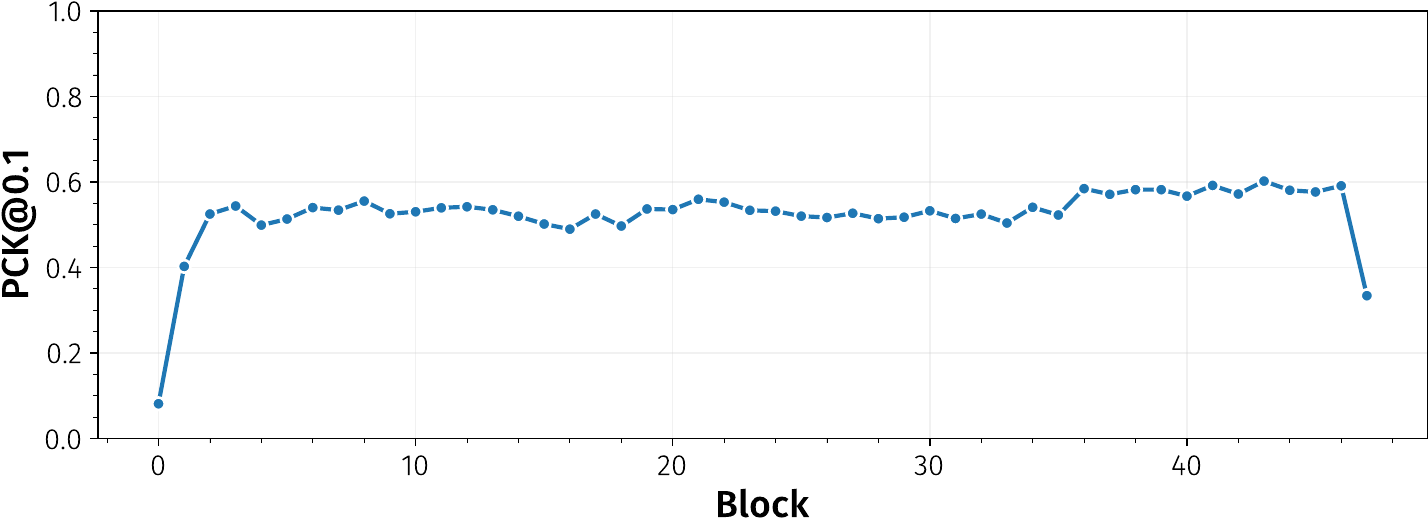}
    \caption{Transformer-block sweep for selecting the LTX-2 feature map used by the Track4Gen baseline. We compute correspondences on intermediate feature maps and compare them to ground-truth correspondences derived from TapNext~\cite{zholus2025tapnext} tracks, averaged across 500 Koala videos. Features after block $43$ yield the best correspondence quality and are used for track supervision in the Track4Gen baseline.}
    \label{fig:appendix_ltx_track_block}
\end{figure}

\Cref{fig:appendix_ltx_track_block} shows the block sweep used to instantiate the Track4Gen baseline in~\cref{subsec:video_gen_exp}. The best correspondence quality occurs after block $43$, which is therefore used for the track-supervision baseline in the controlled comparison.

\section{Additional Qualitative Results}

\begin{figure}[t]
    \centering
    \includegraphics[width=\linewidth]{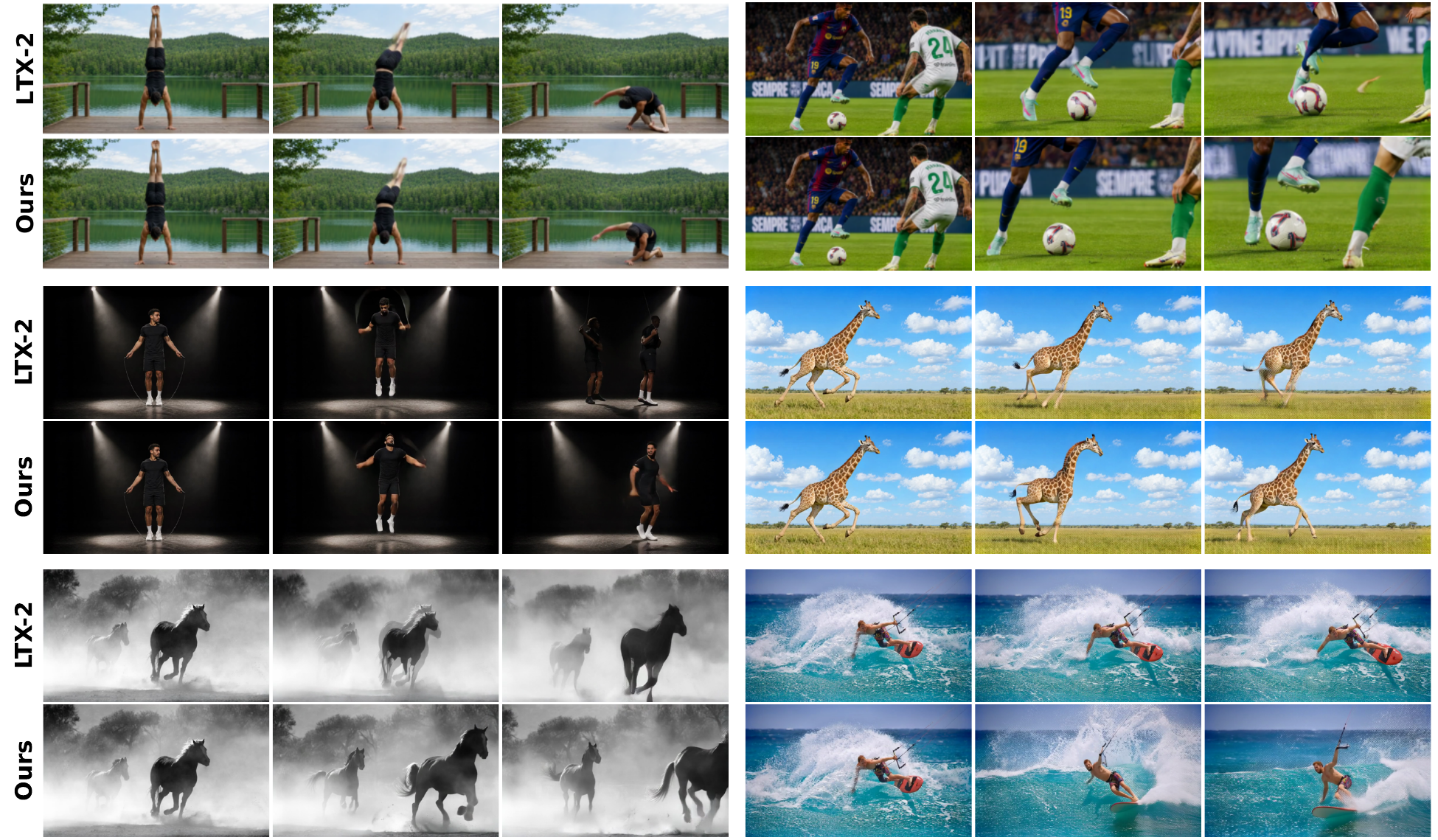}
    \caption{Additional qualitative TI2V comparison. Each example shows the fixed start frame followed by two later frames, generated by LTX-2 and our model with the same seed. The two examples at the top extend~\cref{fig:koala_samples}; the jump-rope and giraffe examples use VideoJAM-bench prompts, and the horses and kitesurfer examples use VBench-I2V start frames. For the jump-rope sequence, LTX-2 splits the person into two duplicated bodies, while our model preserves a single coherent subject throughout the motion. For the running giraffe, LTX-2 produces ghosted and blurred legs in later frames, while our model keeps the limbs well-defined during locomotion. For the galloping horses, LTX-2 produces a ghosted double outline of the front horse, while our model renders a coherent gallop. For the kitesurfer, LTX-2 remains nearly static, while our model generates a dynamic carve with a consistent body.}
    \label{fig:appendix_ltx_qual_samples}
\end{figure}

\Cref{fig:appendix_ltx_qual_samples} shows additional qualitative TI2V comparisons: two examples extending~\cref{fig:koala_samples}, examples on prompts from the VideoJAM-bench TI2V evaluation set used in~\cref{tab:main_vbench}, and examples on start frames with their captions from the VBench-I2V image suite. These examples use matched start frames and seeds, so differences primarily reflect how the models respond to the same initial condition.

\section{Explanation of Shortcut Metrics}
\label{sec:shortcut_metrics}
We define a shortcut solution when the model encodes the entire target $x_{t+1}$ in the motion token instead of only the motion information needed to warp the context frame (\cref{sec:preventing_shortcuts}). To test that, we measure whether the model can still reconstruct the target when crucial information is missing. As such, a lower reconstruction metric (here PSNR) is preferred, as it means the model cannot reconstruct the target frame solely from the motion token.

We consider two cases: \emph{wrong context} means we give the decoder a random context frame, meaning that if the decoder is truly warping, it will not be able to reconstruct. \emph{wrong target motion} means that the target frame that the motion encoder receives is random, simulating a cut in the video. Since the context frame will not be informative for reconstruction in such a setting, we also expect bad decoder performance if we only encode motion.

\FloatBarrier
\section{Gemini Prompt for Automatic Labeling and Clipping}
\label{gemini-prompt}
This is the structured prompt used by the automatic annotation pipeline described in~\cref{subsec:data_eval}.

\begin{verbatim}
You are labeling an Olympic diving broadcast chunk.

Extract all live dive attempts shown in the chunk. A dive attempt starts when the athlete is on the diving board and ends when the athlete has fully entered the water. Exclude footage from underwaters.

Each performance must correspond to one dive attempt. For that attempt, return all cut-free continuous clips belonging to it that show the main jump, e.g. live clip and any replay clips.

For each performance, populate:
- athlete_names
- country_codes
- event_title
- phase_or_round
- score_text
- score_value
- rank_or_place
- jump_name
- jump_identifier
- body_position
- difficulty
- final_score
- clips

For each clip, populate:
- start_timestamp
- end_timestamp
- viewpoint
- slow_motion

Rules:
- Return only valid JSON matching the schema.
- Do not invent information.
- Use null when text is not visible or confidence is low.
- Each clip must be a single uninterrupted cut-free visual clip that belongs to an athlete's performance.
- A clip must never cross a broadcast cut.
- If the broadcast transitions using a fade or dissolve, do not include any transition frames inside a clip. End the earlier clip before the fade or dissolve begins, and start the next clip only after the fade or dissolve has fully finished.
- Apply the same rule to animated or graphic transitions, such as logo wipes, bumpers, or other transition effects. Do not include the transition itself in either clip.
- Each clip start_timestamp must be <= end_timestamp.
\end{verbatim}

\section{Compute Resources}
Each fine-tuning run takes approximately 12 hours on 32 H200 GPUs (384 H200-GPU-hours per run). Stage I-A and Stage I-B motion-module pretraining together require approximately 96 H200-GPU-hours. Including loss-weight sweeps, baseline reproductions, and exploratory runs that did not make it into the paper, the full project consumed roughly 5000 H200-GPU-hours in total.

\section{Broader Impacts}

Improving motion fidelity in video diffusion models lowers the barrier to producing convincing synthetic video. This carries the standard risks associated with high-quality generative video: misuse for political or commercial disinformation, non-consensual content, impersonation of public figures, and amplification of low-quality or misleading footage. The diving testbed in particular shows that the same backbone, once made motion-faithful, can be steered toward fine-grained outcomes (jump type, score), which generalizes the same concern to specialized domains where viewers may be less prepared to spot synthetic content. We mitigate these risks by not releasing model weights or training data at submission time, by relying on publicly available footage, and by inheriting the safeguards of the LTX-2 backbone we build on. Standard mitigations such as provenance watermarking and forensic detectors remain orthogonal and important.

On the positive side, motion-faithful generation supports applications where the temporal structure of a video carries the primary information: sports analysis and coaching (where small motion differences distinguish athlete performance), action understanding and imitation learning, accessibility (e.g.\ richer assistive or descriptive video), and synthetic data generation for downstream perception tasks where motion semantics matter. The proposed motion alignment loss is also training-only, which means it does not change the inference-time behavior of the deployed video model and therefore does not introduce new inference-side attack surfaces beyond those of the underlying backbone.

\end{document}